\documentclass[conference]{IEEEtran}
\usepackage{times}

\usepackage[numbers]{natbib}
\usepackage{multicol}
\usepackage[bookmarks=true]{hyperref}
\usepackage{xcolor}
\usepackage{amsmath}       
\usepackage{amssymb}       
\usepackage{amsthm}        
\usepackage{algorithm}     
\usepackage{algpseudocode} 
\usepackage{booktabs}
\usepackage{adjustbox}
\usepackage{graphicx}

\theoremstyle{definition}

\providecommand{\ours}{DASH}

\makeatletter
\g@addto@macro\normalsize{%
  \setlength\abovedisplayskip{4pt plus 2pt minus 2pt}%
  \setlength\belowdisplayskip{4pt plus 2pt minus 2pt}%
  \setlength\abovedisplayshortskip{0pt plus 2pt}%
  \setlength\belowdisplayshortskip{2pt plus 2pt minus 1pt}}
\makeatother

\begin{document}

\title{DASH: Drifting Across SE(3) in a Single sHot}

\author{Anurag Maurya, Devesh Kumar Jha}



%

\makeatletter
\def\captionof#1{\def\@captype{#1}\caption}
\makeatother
\twocolumn[{%
\renewcommand\twocolumn[1][]{#1}%
\maketitle
{\centering
  \includegraphics[width=\textwidth]{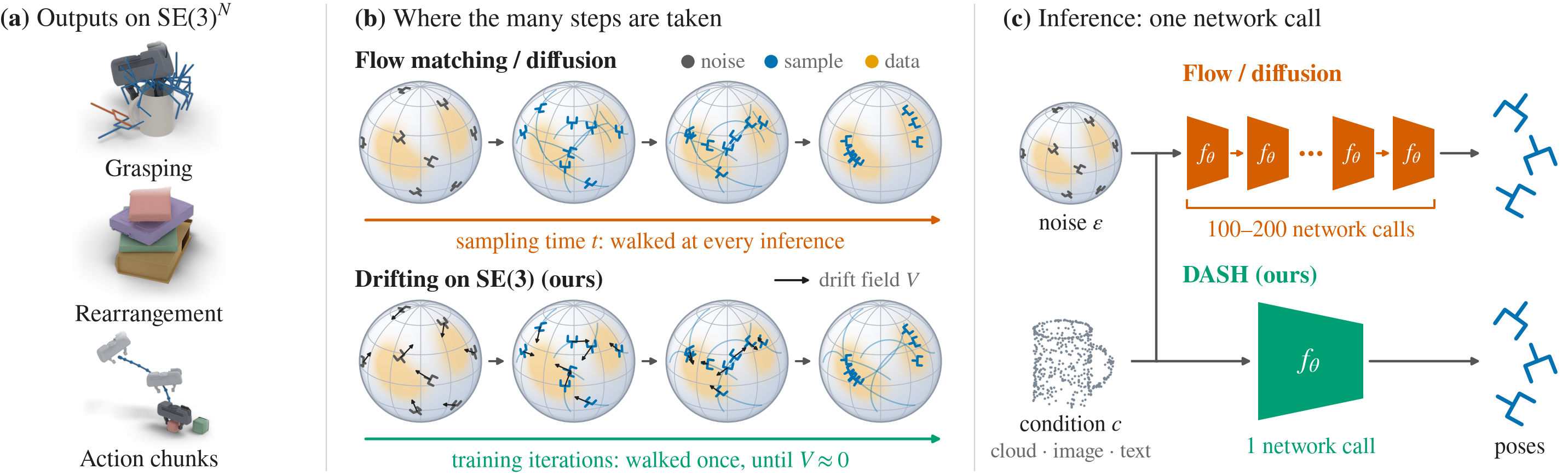}\vspace{-6pt}
  \captionof{figure}{
  (a)~Many robot outputs, such as grasps, object rearrangements and action
  chunks, are poses on $\mathrm{SE}(3)$.
  (b)~Poses drawn on a sphere. Flow matching and diffusion (top) move noise
  to data step by step, and repeat this at every inference. Drifting
  (bottom) learns the path once during training, so inference takes a single step.
  (c)~At inference, flow and diffusion need tens to hundreds of network calls per sample, while \ours{} needs only one.}
  \label{fig:method}
\par}
\vspace{2pt}
}]

\begin{abstract}
Generative models on $SE(3)$ are central to several robotics applications. However, existing approaches based on diffusion and flow matching typically require multiple network evaluations to generate a single sample, resulting in substantial inference costs. We introduce DASH (Drifting Across $SE(3)$ in a Single sHot), a one-step generative framework that enables efficient generation while preserving the underlying geometric structure. We extend drifting models to $SE(3)$ and its product spaces. Our formulation combines a scale-matched product Laplace kernel, kernel-gradient-based displacements, and Sinkhorn normalization for stable drift estimation. We evaluate DASH as a drop-in replacement in three robotics systems. With one network evaluation, it outperforms diffusion on object rearrangement ($200\times$ faster) and nearly matches flow matching on grasp generation ($2$--$10\times$ faster) and diffusion on visuomotor policies ($70\times$ faster).
\end{abstract}

\IEEEpeerreviewmaketitle

\section{Introduction}
\label{sec:intro}

Generative models have become the standard way for robots to decide where to act. Diffusion~\cite{ho2020ddpm} and flow-matching~\cite{lipman2023flow} models now produce 6-DoF grasps~\cite{lin2024equigraspflow}, end-effector action chunks for visuomotor policies~\cite{chi2023diffusion,wang2024equidiff}, and object arrangements from language instructions~\cite{liu2023structdiffusion}. All of these outputs are rigid-body poses, i.e., elements of $\mathrm{SE}(3)$ (Fig.~\ref{fig:method}a), and are inherently multimodal: a mug can be grasped by its rim or handle, and a stack can be built in multiple ways.

However, the diffusion and flow models used in these systems are not efficient. They rely on iterative sampling, requiring tens to hundreds of network evaluations to generate a single sample: each inference walks the whole path from noise to data again (Fig.~\ref{fig:method}b, top; Fig.~\ref{fig:method}c). This introduces substantial latency and computational costs, limiting their use in real-time control, large-scale candidate generation, and deployment on resource-constrained robotic platforms. Cutting the number of steps usually costs quality or requires distilling a multi-step teacher~\cite{prasad2024consistency}. This motivates single-step generators on $\mathrm{SE}(3)$.

Drifting models~\cite{deng2026drifting} offer an alternative to diffusion and flow-based generative models. They learn a one-step generator in Euclidean spaces by modelling interactions between generated samples and training data, without requiring iterative sampling or a pretrained teacher. During training, samples traverse the path from noise to data gradually, guided by a drift field that vanishes at the data distribution (Fig.~\ref{fig:method}b, bottom). Although drifting has recently been extended to other geometric domains, including spheres, hyperbolic spaces, and simplices~\cite{kgd2026,li2026rwgf}, its application to rigid-body pose generation on $\mathrm{SE}(3)$ in robotics remains unexplored. 

We introduce \ours{} (\textbf{D}rifting \textbf{A}cross
$\mathrm{SE}(3)$ in a \textbf{S}ingle s\textbf{H}ot), the
first application of drifting to rigid-body pose generation
on $\mathrm{SE}(3)$ in robotics. We first design a drifting
process on $\mathrm{SE}(3)^N$ that generates valid rigid-body
poses in a single network forward pass (Fig.~\ref{fig:method}c). We introduce three key design choices: a scale-matched
product kernel, Sinkhorn-based weighting to prevent the
drift field from vanishing at initialisation, and a drift
field that combines individual pose attraction with joint
sample-level repulsion. Together, these components capture
interactions between pose configurations while respecting
the geometry of rigid-body poses and preserving one-step
generation.

We validate \ours{} across three established robotics systems: EquiGraspFlow~\cite{lin2024equigraspflow}, StructDiffusion~\cite{liu2023structdiffusion}, and EquiDiff~\cite{wang2024equidiff}, replacing their flow- and diffusion-based generative backbones with our drifting formulation. \ours{} matches or surpasses baseline performance across the evaluated tasks while requiring only a single inference step. We also demonstrate practical efficiency on consumer-grade hardware, generating a visuomotor action chunk in 0.72\,s on the Jetson Orin CPU, versus 10.9\,s for diffusion on its GPU (15$\times$ faster), which makes deployment on low-cost hardware practical. Where latency is not the bottleneck, the same compute buys more samples for search and re-ranking: ranking 10 \ours{} samples raises rearrangement success from 0.326 to 0.372.

Our contributions are summarised as follows:

\begin{itemize}
    \item We extend drifting to rigid-body pose generation on $\mathrm{SE}(3)^N$, producing valid poses in a single forward pass.

    \item We develop a geometric formulation comprising a scale-matched product kernel, Sinkhorn-based weights to prevent vanishing drift at initialisation, and a field combining per-pose attraction with joint sample-level repulsion.

    \item We validate one-step drifting across grasp generation, language-conditioned multi-object rearrangement, and visuomotor policy learning, demonstrating its potential as an efficient alternative to iterative generative models.
\end{itemize}


\section{Related Work}
\label{sec:related}

\paragraph{Generative models on $\mathrm{SE}(3)$ in robotics.}
Diffusion and flow models are widely used to generate rigid-body poses, including 6-DoF grasps~\cite{lin2024equigraspflow}, visuomotor action chunks~\cite{wang2024equidiff}, and language-conditioned object arrangements~\cite{liu2023structdiffusion}. Some methods also model the geometry of $\mathrm{SE}(3)$ directly~\cite{chen2024rfm}. However, sampling typically requires integrating an SDE or ODE over tens to hundreds of network evaluations. Riemannian MeanFlow~\cite{meanflow2025} learns the flow map directly to reduce sampling steps, but performs poorly at one step in our experiments. Drifting offers an alternative for one-step generation without a teacher or numerical solver.

\paragraph{Drifting models.}
Drifting~\cite{deng2026drifting} trains one-step generators by moving samples towards the data along a kernel field. Follow-ups use kernel-gradient fields~\cite{kgd2026} and Sinkhorn normalisation against mode collapse~\cite{he2026sinkhorn,li2026rwgf}, and extend drifting to spheres, hyperbolic spaces and simplices, mostly for unconditional or class-conditional generation. Drift-React~\cite{schlama2026driftreact} generates reaction pathways in $\mathbb{R}^{3N}$ and handles rotations by aligning samples rather than generating them. Drifting policies~\cite{gao2026driftpolicy,xu2026ada3drift,koo2026dfp,yang2026idp} generate actions as Euclidean vectors, not as poses on $\mathrm{SE}(3)$.

\textbf{Positioning.}
Extending drifting to conditioned generation on $\mathrm{SE}(3)^N$ presents three challenges. First, rotations and translations have different scales, requiring kernels beyond existing spectral kernels for spheres. Second, each conditioning input may have only one demonstration, making drift estimation difficult. Third, uniformly sampled initial rotations can be far from the data, causing standard kernel normalisation to produce vanishing drift. We address these challenges through the design choices detailed in Section~\ref{sec:method}.

\section{DASH: Drifting Across SE(3)}
\label{sec:method}

\subsection{Problem Formulation}
\label{sec:problem}

We generate a tuple of $N$ poses $X=(X^1,\dots,X^N)\in\mathrm{SE}(3)^N$, with $X^s=(R^s,t^s)$, $R^s\in\mathrm{SO}(3)$ and $t^s\in\mathbb{R}^3$, such as an action chunk or the objects of a scene; shorter tuples are padded. Each observation $c$ (a point cloud, image history or language instruction) comes with \emph{one} demonstration $Y$. The per-condition spread is then set by the repulsion; multimodality is learned by amortisation across conditions, as in diffusion. We learn a generator $X=f_\theta(\varepsilon;c)$ that samples $p(X\mid c)$ in one network evaluation, with $\varepsilon\sim p_0$ the upstream prior (e.g.\ uniform rotations and Gaussian translations). For each $c$, a batch holds $G$ generated tuples $X_1,\dots,X_G$.

\subsection{One-Step Generation via Drifting}
\label{sec:drift}

Drifting~\cite{deng2026drifting} trains a one-step generator by moving each generated sample along a
\emph{drift field}: a kernel-weighted pull towards the data $p$ minus a kernel-weighted push away from
the generated samples $q$,
\begin{equation}
\begin{aligned}
  V(x)={}&\frac{\mathbb{E}_{p}[k(x,y)(y-x)]}{\mathbb{E}_{p}[k(x,y)]}\\
        &-\frac{\mathbb{E}_{q}[k(x,y)(y-x)]}{\mathbb{E}_{q}[k(x,y)]},
\end{aligned}
  \label{eq:drift}
\end{equation}
with the Laplace kernel $k(x,y)=e^{-\lVert x-y\rVert/\tau}$. The field is anti-symmetric in $p$ and $q$, so it vanishes when $q=p$. The generator learns to take one step along it by minimising $\mathbb{E}_{\varepsilon}\lVert x-\operatorname{sg}(x+V(x))\rVert^2$, $x=f_\theta(\varepsilon)$, with stop-gradient $\operatorname{sg}$. We next replace $y-x$ and $x+V$, which assume a vector space.

\subsection{Drifting on SE(3)}
\label{sec:se3}

We treat $\mathrm{SE}(3)$ as $\mathrm{SO}(3)\times\mathbb{R}^3$; the displacement from $X$ to $Y$ is the logarithm map~\cite{sola2018micro}
\[
  \operatorname{Log}_X(Y)=\bigl(\log(R_X^{\top}R_Y)^{\vee},\; t_Y-t_X\bigr)\in\mathbb{R}^6,
\]
while a step $(\omega,v)$ updates $X$ by the exponential map $\operatorname{Exp}_X(\omega,v)=(R_X e^{\widehat\omega},\,t_X+v)$, where $\widehat{\cdot}$ maps $\mathbb{R}^3$ to $\mathfrak{so}(3)$ and $(\cdot)^{\vee}$ inverts it.
We obtain the $\mathrm{SE}(3)$ drift field by replacing $y-x$ in Eq.~\eqref{eq:drift} with $\operatorname{Log}_X(Y)$. Since these displacements lie in the tangent space at $X$, weighted averaging and kernel normalisation remain unchanged.

\paragraph{Training Objective.}
We map the drift field back to a valid pose using the exponential map and train the generator to match this target:
\begin{equation}
  \mathcal{L}=\mathbb{E}_{\varepsilon}\;d^2\bigl(X,\operatorname{sg}(\operatorname{Exp}_X V)\bigr),
  \label{eq:loss}
\end{equation}
where $d^2=d_R^2+d_t^2$, with rotation angle $d_R=\lVert\log(R_X^{\top}R_Y)^{\vee}\rVert$ and translation distance $d_t=\lVert t_X-t_Y\rVert$. The gradient of $\tfrac12 d^2(X,Y)$ with respect to $X$ is $-\operatorname{Log}_X(Y)$, giving each sample the same update, $-2V$, as in the Euclidean case. We clamp the norm of the rotational part of $V$ below $\pi$.

{\paragraph{Tuples.}
\label{sec:tuple}
For tuples, we apply the logarithm and exponential maps independently to each pose. For pose $s$, the rotational and translational displacements are
\[
  \ell^{s}_{R}(X,Y)=\log\bigl((R_X^{s})^{\top}R_Y^{s}\bigr)^{\vee},\qquad
  \ell^{s}_{t}(X,Y)=\lambda\,(t_Y^{s}-t_X^{s}),
\]
where $\lambda$ (radians per metre) is the ratio of the mean rotation angle to the mean translation distance between demonstrations of different conditions estimated from training data. This puts both components on the same scale. Let $V^{s}_{i,b}$ denote the field for sample $i$, pose $s$, and block $b\in\{R,t\}$. The target pose is
$\widehat X^{s}_i=\bigl(R^{s}_i e^{\widehat V^{s}_{i,R}},\;t^{s}_i+V^{s}_{i,t}/\lambda\bigr)$,
and Eq.~\eqref{eq:loss} becomes
\begin{equation}
  \mathcal{L}=\frac{1}{6}\,\operatorname*{mean}_{i,s}\Bigl(
  \bigl\lVert\ell^{s}_{R}(X_i,\operatorname{sg}\widehat X_i)\bigr\rVert^2+
  \bigl\lVert\ell^{s}_{t}(X_i,\operatorname{sg}\widehat X_i)\bigr\rVert^2\Bigr).
  \label{eq:loss-tuple}
\end{equation}
Padded poses are excluded from all sums. Sec.~\ref{sec:kernel} defines the weights and Sec.~\ref{sec:field} the directions.
}

\begin{figure}[t]
  \centering
  \includegraphics[width=\linewidth]{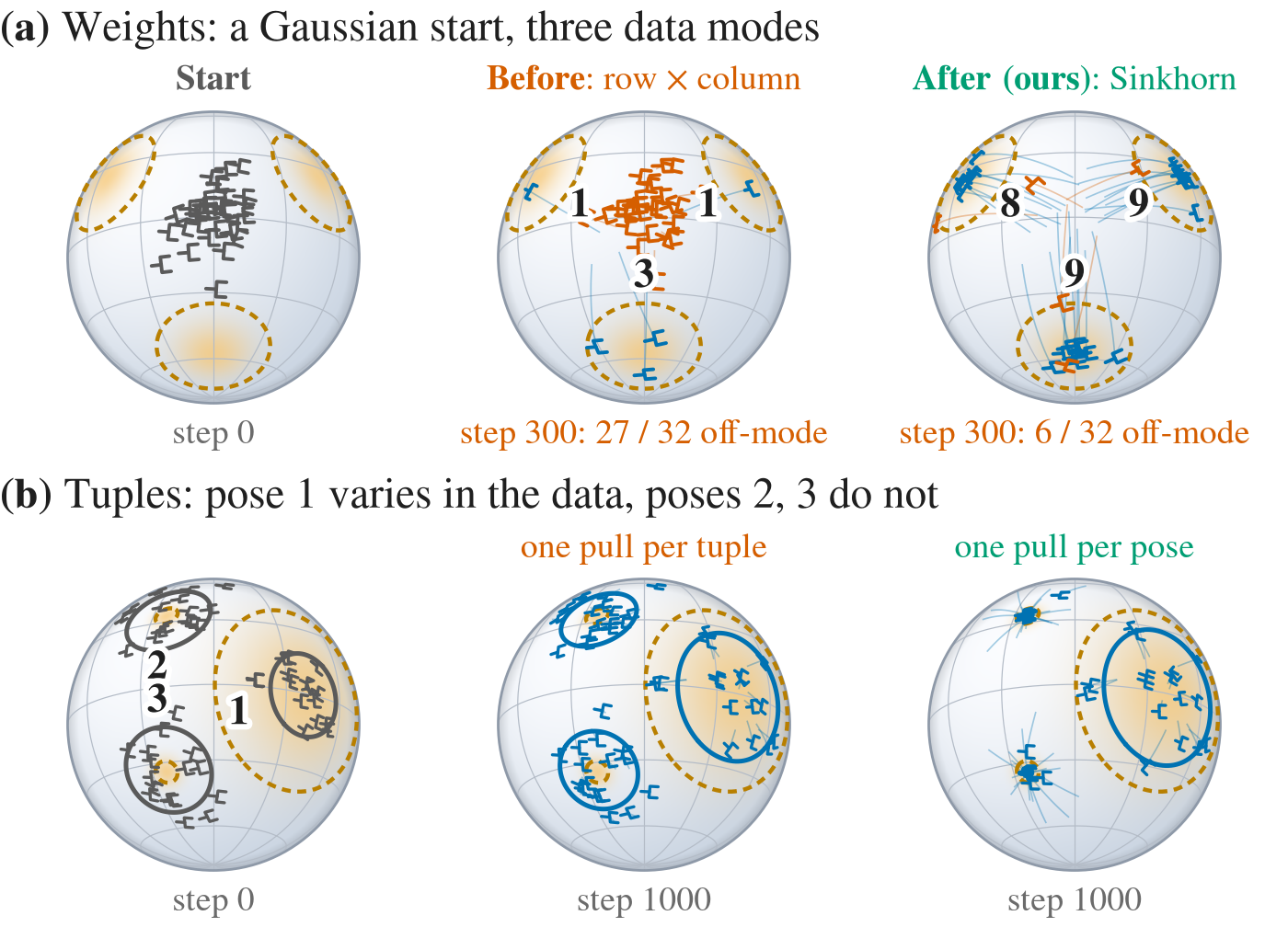}\vspace{-12pt}
  \caption{\textbf{What the two field changes do} (toy on $\mathrm{SO}(3)$, several data points per mode; orange: data).
  (a)~With row$\times$column weights, most samples miss the data modes (red); with Sinkhorn weights, they cover all three.
  (b)~With one pull per tuple, poses 2 and 3 stay spread out; with one pull per pose, they converge onto the data.}
  \label{fig:field}
\end{figure}

\subsection{Kernel and Sinkhorn Weights}
\label{sec:kernel}

\paragraph{Product Kernel.}
Rotations and translations have different units, so a kernel on one raw distance is dominated by one of them and must be retuned per task and tuple size. We instead multiply a rotation and a translation Laplace kernel over the whole tuple,
\begin{equation}
  k(X,Y)=\exp\bigl(-D(X,Y)/\tau\bigr),\qquad D=D_R+D_t,
  \label{eq:kernel}
\end{equation}
with block distances $D_R=\bigl(\sum_{s}\lVert\ell^{s}_{R}\rVert^2\bigr)^{1/2}$ and $D_t=\bigl(\sum_{s}\lVert\ell^{s}_{t}\rVert^2\bigr)^{1/2}$. Since $\lambda$ rescales translations to the rotation scale, both blocks contribute equally and one bandwidth fits both: $\tau=\rho\,\bar D_R$, with $\bar D_R$ the mean $D_R$ between demonstrations of different conditions. A single hyperparameter, $\rho=0.1$, then works for all three systems and any $N$.

\paragraph{Sinkhorn Weights.}
The kernel matrix is normalised to balance the pull towards the data against the push between samples. Deng et al.~\cite{deng2026drifting} divide each entry by the geometric mean of its row and column sums. This underperforms on $\mathrm{SE}(3)$ with one demonstration: at initialisation, rotations are random, so generated samples are much closer to each other than to the data, and the weight on the data decays as $e^{-(d^{+}-d^{-})/2\tau}$, with $d^{\pm}$ the distances to the data and to the other samples.
We instead use Sinkhorn normalisation~\cite{cuturi2013sinkhorn,he2026sinkhorn,li2026rwgf}. For one condition, $K\in\mathbb{R}^{G\times(G+1)}$ holds $K_{ij}=k(X_i,X_j)$ for $j\le G$ (diagonal removed) and $K_{i,G+1}=k(X_i,Y)$. Ten alternating rescalings to uniform row and column marginals (log domain, columns last) give $\widetilde K$: every sample (row) gets the same mass, and so does every column, including the demonstration's, however far apart they are. Every sample is thus pulled towards the data from the first step, and in a toy example samples spread over all modes (Fig.~\ref{fig:field}a). As in~\cite{deng2026drifting}, attraction and repulsion are weighted by the opposite mass:
\begin{equation}
\begin{aligned}
  a_i&=\tau\,\widetilde K_{i,G+1}\sum_{j\le G}\widetilde K_{ij},\\
  b_{ij}&=\tau\,\widetilde K_{ij}\,\widetilde K_{i,G+1}.
\end{aligned}
  \label{eq:weights}
\end{equation}

\subsection{Field Directions}
\label{sec:field}

\paragraph{Kernel-Gradient Directions.}
With a Laplace kernel, Eq.~\eqref{eq:drift} weights a sample at distance $d$ by $d\,e^{-d/\tau}$, which peaks at $d=\tau$ and blurs fine detail. Following~\cite{kgd2026}, we replace each displacement by the gradient of the log-kernel, $\ell^{s}_{b}/D_b$ per block. With Sinkhorn weights and $N{=}1$, this is the Sinkhorn drifting field with a $W_1$ cost~\cite{li2026rwgf}.

\begingroup\paragraph{Per-Pose Attraction.}
The exact gradient of Eq.~\eqref{eq:kernel} divides each pose's displacement by the joint distance $D_R$ or $D_t$. A pose with a small error then gets a weak pull whenever another pose has a large one. In a scene, the uncertain structure frame weakens the pull on every object, and well-placed poses barely move (Fig.~\ref{fig:field}b). We therefore normalise the attraction per pose and block,
\begin{equation}
  U^{s}_{b}(X_i\to Y)=\frac{\ell^{s}_{b}(X_i,Y)}{\lVert\ell^{s}_{b}(X_i,Y)\rVert},
  \qquad b\in\{R,t\},
  \label{eq:attract}
\end{equation}
so every pose is pulled towards its demonstration at full strength. This keeps the direction of each pull and only changes its size: if all poses have similar errors, it multiplies the joint pull by $\sqrt{N}$.

\paragraph{Joint Repulsion.}
Repulsion is normalised jointly,
\begin{equation}
  W^{s}_{b}(X_i\to X_j)=\frac{\ell^{s}_{b}(X_i,X_j)}{D_b(X_i,X_j)}.
  \label{eq:repel}
\end{equation}
Samples are pushed apart along the direction in which the whole tuples differ, so the poses that disagree most get most of the push. This couples the poses of a tuple and keeps diversity where the data allow it.

\paragraph{Field.}
Combining Eqs.~\eqref{eq:weights}--\eqref{eq:repel}, the field at sample $X_i$, pose $s$ and block $b$ is
\begin{equation}
  V^{s}_{i,b}=a_i\,U^{s}_{b}(X_i\to Y)-\sum_{j\ne i}b_{ij}\,W^{s}_{b}(X_i\to X_j),
  \label{eq:field}
\end{equation}
trained with Eq.~\eqref{eq:loss-tuple}. For $N{=}1$, Eqs.~\eqref{eq:attract} and~\eqref{eq:repel} coincide. For $N{>}1$, the stronger pull no longer exactly balances the push at $q{=}p$; like classifier-free guidance~\cite{ho2022cfg}, it trades some diversity for precision.

\endgroup

\begin{figure*}[!t]
  \centering
  \includegraphics[width=\textwidth]{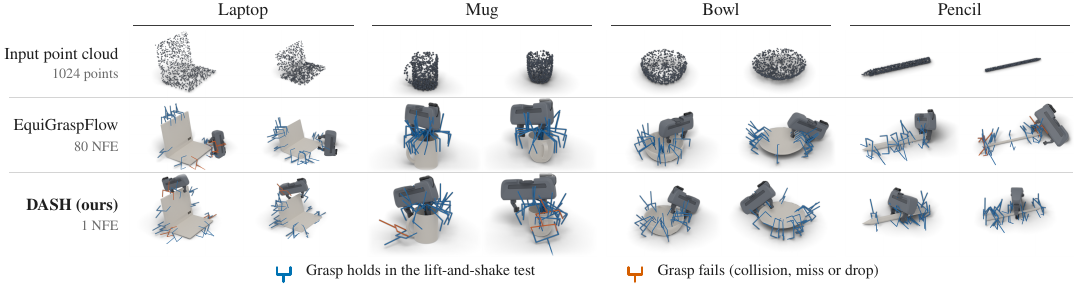}\vspace{-12pt}
  \caption{\textbf{Qualitative grasps on EquiGraspFlow.} Input point clouds, EquiGraspFlow samples (80 NFE) and \ours{} samples (1 NFE). Blue grippers succeed in the MuJoCo lift-and-shake test; orange grippers fail.}
  \label{fig:egf-qual}
\end{figure*}

\begin{figure*}[!t]
  \centering
  \includegraphics[width=\textwidth]{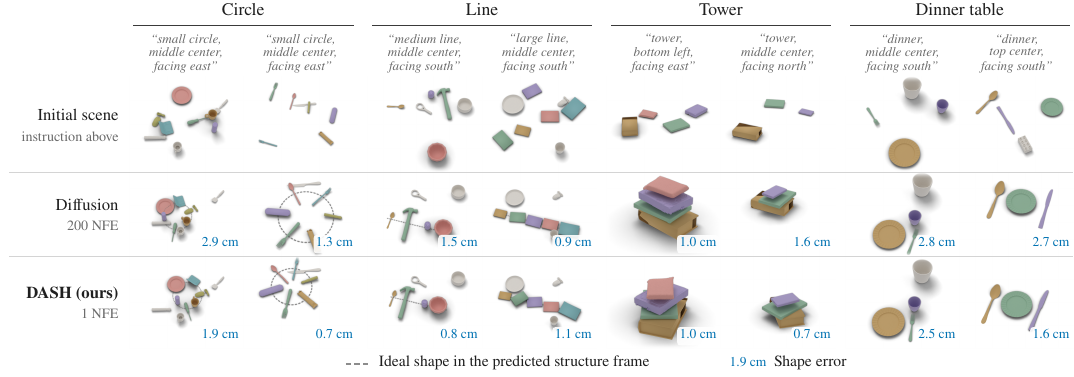}\vspace{-16pt}
  \caption{\textbf{Qualitative rearrangements on StructDiffusion.} Held-out scenes and their language instructions, with arrangements from diffusion (200 NFE) and \ours{} (1 NFE). Dashed lines show the target shape; blue numbers give the shape error.}
  \label{fig:sd-qual}
\end{figure*}

\section{Experiments}
\label{sec:exp}

We evaluate \ours{} as a drop-in replacement for the generative backbone of three robotics systems: grasp generation, multi-object rearrangement and visuomotor policies. The experiments answer two questions:
\begin{enumerate}
  \item[\textbf{Q1}] How good are \ours{}'s samples with a single network call, against multi-step and other one-step models? (Secs.~\ref{sec:exp-egf}--\ref{sec:exp-equidiff})
  \item[\textbf{Q2}] How much time does a single call save in practice, on a laptop and on an embedded board, with and without a GPU? (Sec.~\ref{sec:exp-speed})
\end{enumerate}

\subsection{Baselines and training}
\label{sec:exp-baselines}

For a fair comparison, we keep each system in its released implementation
and change only the generative algorithm. Besides each system's own
sampler, we port three methods to the same pose manifolds, keeping its
encoder, pose network, prior, data pipeline and evaluation. The methods
thus differ only in the training objective and the number of network
calls.

\paragraph{RFM~\cite{chen2024rfm}.} Flow matching along geodesics:
$R_t = R_0\,\mathrm{Exp}(t\,\mathrm{Log}(R_0^\top R_1))$ for rotations and
linear interpolation for translations. The unchanged network predicts a body-frame velocity, integrated with $K$ Euler steps.

\paragraph{RMF~\cite{meanflow2025}.} The network predicts the average
velocity over an interval $[t, r]$ and is trained with the Riemannian
MeanFlow identity (one Jacobian-vector product, the authors' SE(3) time
sampling). Its only change is an extra input for $r - t$ (+0.1\% parameters). We sample with 1 and 4 calls.

\paragraph{KGD~\cite{kgd2026}.} Kernel-gradient drifting with the authors'
settings (Laplace kernel, three temperatures, row/column geometric-mean
normalisation), with the sphere operations replaced by the SE(3)
distance, Log and Exp. It uses the same one-call generator as \ours{};
only the drift field differs.

\paragraph{Training and evaluation.}
All methods use the same data, augmentation, optimiser, schedule, batch size, training budget, and checkpoint selection. For \ours{} and KGD, we fix the upstream network's time input to $0$, enabling one-call generation from the upstream prior: a random rotation and Gaussian translation for EquiGraspFlow, and Gaussian noise for the other tasks. For $\mathrm{SO}(3)$-equivariant networks such as EquiGraspFlow, the rotation-invariant prior preserves equivariance. Otherwise, rotations are represented using the continuous 6D representation~\cite{zhou2019continuity}. Results are averaged over three training seeds. Tables~\ref{tab:egf}--\ref{tab:equidiff} are timed on one NVIDIA L40S.

\subsection{Grasp generation: EquiGraspFlow}
\label{sec:exp-egf}

Given the point cloud of a single object, the task is to generate many
6-DoF grasps, each a gripper pose in $\mathrm{SE}(3)$, from which a planner
can pick a reachable one. EquiGraspFlow~\cite{lin2024equigraspflow} (EGF)
does this with flow matching (20 RK4 steps; 80 NFE). All methods use EGF's equivariant networks and train for 100k steps with 4 objects per step, keeping the checkpoint with the best validation EMD. We report EMD, the Earth Mover's Distance between generated and
ground-truth grasps under the $\mathrm{SE}(3)$ geodesic distance (lower is
better; 3 test seeds), and success, the fraction of grasps that hold the
object through a MuJoCo~\cite{todorov2012mujoco} lift-and-shake test (GT grasps: 96.9\%). Table~\ref{tab:egf} reports the results and Fig.~\ref{fig:egf-qual} shows example grasps.

\begin{table}[t]
  \centering
  \caption{\textbf{EquiGraspFlow.} Test EMD $\downarrow$, MuJoCo grasp
  success $\uparrow$ (mean $\pm$ std over 3 test seeds), and sampling time
  $\downarrow$ (median ms per 1{,}000 grasps for one point cloud).}
  \label{tab:egf}
  \small
  \setlength{\tabcolsep}{4pt}
  \begin{adjustbox}{max width=\linewidth}
  \begin{tabular}{l c c c c}
    \toprule
    Method & NFE & EMD & Success (\%) & Time (ms) \\
    \midrule
    EGF               & 80  & \textbf{0.281} & \textbf{88.5 $\pm$ 0.3}          & 230 \\
    RMF                        & 1   & 0.293          & 71.5 $\pm$ 0.6          & 24  \\
    KGD                        & 1   & 0.287          & 75.0 $\pm$ 0.5          & 24  \\
    \ours{}           & 1   & 0.283             & 87.1 $\pm$ 0.4          & \textbf{24} \\
    \bottomrule
  \end{tabular}
  \end{adjustbox}
\end{table}

With one call, \ours{} is within 0.002 EMD of EGF at 80 calls and
within 1.4 points of its grasp success (Table~\ref{tab:egf}). Among
one-call methods it grasps best: +15.6 points over RMF and +12.1 over KGD.

\subsection{Multi-object rearrangement: StructDiffusion}
\label{sec:exp-sd}

Given a scene with up to 7 objects and a language instruction naming a
structure (circle, line, tower or dinner table), the task is to place every
object so that together they form that structure. The output is one pose
per object plus a structure frame, a tuple on $\mathrm{SE}(3)^{1+N}$.
StructDiffusion~\cite{liu2023structdiffusion} generates it with 200-step
diffusion. We retrain diffusion and all other methods for 100k steps with Adam ($10^{-4}$) and batch 64. We score 10 samples on each of $\sim$700 held-out scenes: a sample
succeeds if the language constraints, the shape rule (3\,cm) and a
PyBullet stability check all hold (GT: 98.6\%). ``+disc'' ranks the samples
with upstream's collision discriminator and keeps the top one. Results are in Table~\ref{tab:sd}, examples in Fig.~\ref{fig:sd-qual}.

  \begin{table}[t]
    \centering
    \caption{\textbf{StructDiffusion}, held-out ($\sim$700 scenes). Success $\pm$
    s.e.\ over scenes. +disc: top-1 of 10 by the collision discriminator}
    \label{tab:sd}
    \small
    \setlength{\tabcolsep}{4pt}
    \begin{adjustbox}{max width=\linewidth}
    \begin{tabular}{l c c c c}
      \toprule
      Method & NFE & s/scene & Success & +disc \\
      \midrule
      Structdiffusion            & 200 & 5.1 & 0.251 $\pm$ .011 & 0.288 \\
      RFM                           & 100 & 0.49 & 0.263 $\pm$ .011 & 0.307 \\
      RFM                           & 10  & 0.07 & 0.267 $\pm$ .012 & 0.319 \\
      RMF                           & 4   & 0.04 & 0.306 $\pm$ .013 & 0.314 \\
      RMF                           & 1   & 0.03  & 0.0 & 0.0 \\
      KGD                           & 1   & \textbf{0.03} & 0.249 $\pm$ .013 & 0.271 \\
      \ours{} & 1 & \textbf{0.03} & 0.326 $\pm$ .015 & 0.372 \\
      \bottomrule
    \end{tabular}
    \end{adjustbox}
  \end{table}

\ours{} outperforms 200-step diffusion (Table~\ref{tab:sd}), raising success
from 0.251 to 0.326 without re-ranking and from 0.288 to 0.372 with it, using one network call instead of 200. KGD performs on par with
diffusion, and RMF fails at one step but reaches 0.306 with 4 steps.
\ours{}'s remaining errors are mostly on towers, where its one-step
samples underestimate the stacking gaps.

\subsection{Visuomotor policies: EquiDiff}
\label{sec:exp-equidiff}

A visuomotor policy maps camera images to the robot's next motions.
EquiDiff~\cite{wang2024equidiff} predicts a chunk of 16 future end-effector
poses and gripper commands with a 100-step diffusion model that is equivariant to rotations about the vertical axis. A one-step replacement must therefore generate actions as poses on $\mathrm{SE}(3)$. We use image observations, 100
demonstrations per MimicGen~\cite{mandlekar2023mimicgen} task, and
EquiDiff's recipe (AdamW $10^{-4}$, cosine schedule, batch 128, weight EMA) for 200 epochs, with $G=4$ for \ours{}. Following
EquiDiff, we run 50 rollouts every 10 epochs and report the maximum success (Table~\ref{tab:equidiff}). \ours{} needs one network call per action chunk instead of 100 and is far better than EquiDiff at the same one-step cost, but it still trails the full diffusion policy (Table~\ref{tab:equidiff}). 

\begin{table}[t]
    \centering
    \caption{\textbf{EquiDiff Performance on MimicGen}}
    \label{tab:equidiff}
    \small
    \setlength{\tabcolsep}{4pt}
    \begin{adjustbox}{max width=\linewidth}
    \begin{tabular}{l c c c c c c}
      \toprule
      Method & NFE & Time & Stack D1 & Square D2 & Coffee D2 & Hammer Cl.\ D1 \\
      \midrule
      EquiDiff, DDPM   & 100 & 685\,ms          & 0.82          & \textbf{0.22} & \textbf{0.68} & 0.60          \\
      EquiDiff, DDIM \cite{song2021ddim}   & 10  & 70\,ms          & 0.82          & 0.16          & \textbf{0.68} & \textbf{0.64} \\
      EquiDiff, DDIM   & 1   & 11\,ms          & 0.04          & 0.00          & 0.00          & 0.02          \\
      RFM              & 100 & 701\,ms         & 0.73          & 0.14          & 0.59          & 0.58          \\
      RFM              & 10  & 76\,ms          & 0.72          & 0.14          & 0.60          & \textbf{0.64} \\
      RMF              & 4   & 34\,ms          & \textbf{0.94} & 0.20          & 0.58          & 0.54    \\
      RMF              & 1   & 12\,ms          & 0.15          & 0.00          & 0.00          & 0.00     \\
      KGD              & 1   & \textbf{11\,ms} & 0.66          & 0.14          & 0.56          & \textbf{0.64} \\
      \ours{}          & 1   & \textbf{11\,ms} & 0.80          & 0.10          & \textbf{0.68}          & \textbf{0.64} \\
      \bottomrule
    \end{tabular}
    \end{adjustbox}\par\vspace{2pt}
  \end{table}

\subsection{Inference cost}
\label{sec:exp-speed}

Robots often run models on embedded or consumer-grade hardware, where multi-step sampling is slow. For example, EquiDiff takes 1.4\,s per action chunk on a consumer-grade GPU and 10.9\,s on a Jetson Orin. Faster sampling also allows more candidate samples to be generated and ranked. Ranking 10 \ours{} samples improves rearrangement success from 0.326 to 0.372 (Table~\ref{tab:sd}). We measure inference time on an RTX 4080 Laptop GPU with an Intel i9-14900HX and a Jetson Orin NX, using both GPU and CPU. We use no compilation or CUDA graphs, which can benefit all methods equally. Across all processors, \ours{} is 56--77$\times$ faster than each system's released diffusion for policies, 200--211$\times$ for rearrangement, and 1.5--2.3$\times$ for grasp generation (Table~\ref{tab:speed}; ${\sim}10\times$ on the L40S, Table~\ref{tab:egf}). It also runs without a GPU: on a consumer-grade CPU, it generates an action chunk in 0.21\,s, compared to 1.42\,s for diffusion on the GPU. On the Jetson Orin CPU, it takes 0.72\,s, 15$\times$ faster than diffusion on the Orin GPU.

\begin{table}[t]
  \centering
  \caption{\textbf{Inference latency} (s) per call}
  \label{tab:speed}
  \small
  \setlength{\tabcolsep}{3pt}
  \begin{adjustbox}{max width=\linewidth}
  \begin{tabular}{l l c c c c c c}
    \toprule
    & & & \multicolumn{2}{c}{Orin NX} & \multicolumn{2}{c}{Consumer} & \\
    \cmidrule(lr){4-5}\cmidrule(lr){6-7}
    Task & Method & NFE & GPU & CPU & GPU & CPU & Speed-up \\
    \midrule
    Grasps  & EGF       & 80  & 1.39 & 6.78 & 0.19  & 2.04 & \\
            & \ours{}   & 1   & 0.61 & 3.69 & 0.089 & 1.32 & 1.5--2.3$\times$ \\
    \midrule
    Rearr.  & Diffusion & 200 & 32.5 & 135  & 3.59  & 40.8 & \\
            & \ours{}   & 1   & 0.16 & 0.64 & 0.018 & 0.20 & 200--211$\times$ \\
    \midrule
    Policy  & Diffusion & 100 & 10.9 & 40.0 & 1.42  & 14.8 & \\
            & \ours{}   & 1   & 0.14 & 0.72 & 0.021 & 0.21 & 56--77$\times$ \\
    \bottomrule
  \end{tabular}
  \end{adjustbox}
\end{table}

\section{Conclusion} 
\label{sec:conclusion}

\ours{} is a one-step generative model for poses on $\mathrm{SE}(3)$. Without changing the upstream networks, it outperforms 200-step diffusion on object rearrangement, nearly matches flow matching on grasps, and replaces the diffusion policy's 100 network calls with one. \textbf{Limitations and future work} \ours{} does not yet outperform multi-step models in every task. Flow matching grasps slightly better, and the policy trails diffusion, partly due to frequent gripper-command changes. All experiments are conducted in simulation. Future work will improve action consistency and test \ours{} on real robots.



\bibliographystyle{plainnat}
\bibliography{references}

\end{document}